\documentclass[conference]{IEEEtran}

\IEEEoverridecommandlockouts
\usepackage{times}

\usepackage[numbers,sort&compress]{natbib}
\usepackage{multicol}
\usepackage[bookmarks=true]{hyperref}
\usepackage{graphicx}
\usepackage[normalem]{ulem}
\usepackage{xcolor}
\usepackage{tikz}
\usepackage{custom_macros}
\usetikzlibrary{arrows.meta,positioning,fit,patterns,decorations.pathmorphing}

\usepackage[compatibility=false,font=footnotesize,labelsep=period]{caption}
\usepackage[font=footnotesize]{subcaption}

\begin{document}

\title{A Kresling Origami Locomotor with Adaptive Control for Granular Terrain Mobility}

\author{\IEEEauthorblockN{%
Tanmay Dokania$^{1,\ast}$,
Varun Chitiveli$^{1,\ast}$,
Amani Siddiqi$^{1}$,
Ananya Padmanabhan$^{1}$,\\
Harsarth Kalaivanan Raajasekar$^{1}$,
Keegan James Moore$^{1}$,
Ranajay Ghosh$^{2}$ and
Yashwanth Kumar Nakka$^{1}$%
\thanks{$^{\ast}$Equal contribution. \{tdokania3, vchitiveli3\}@gatech.edu}}
\IEEEauthorblockA{$^{1}$Daniel Guggenheim School of Aerospace Engineering, Georgia Institute of Technology, Atlanta, GA 30332, USA\\
$^{2}$Dept.\ of Mechanical and Aerospace Engineering, University of Central Florida, Orlando, FL, USA}}

\maketitle

\begin{abstract}

Achieving reliable locomotion on granular terrain is challenging due to uncertain contact forces, terrain deformation, and varying slip conditions. Addressing these challenges requires co-design of the mechanical structure and the control algorithm. In this study, we present a crawling locomotor based on Kresling origami modules, whose geometric parameters enable tailoring of their force–displacement characteristics and associated energy landscapes. These tunable mechanical properties provide opportunities to shape the locomotor's compliance, elastic energy storage, and restoring forces to facilitate locomotion.
However, fixed periodic gaits may become ineffective as robot–terrain interactions vary. To address this limitation, we develop a slip-aware adaptive control law that adjusts the locomotion gait in response to changing terrain conditions while exploiting the underlying mechanical properties of the Kresling modules. The integration of mechanically tunable origami structures with adaptive control enables the locomotor to maintain forward progression under uncertain interactions with granular terrain.
\end{abstract}
\IEEEpeerreviewmaketitle

\section{Introduction}

With the growing interest in exploring the Moon~\cite{mueller_lunar_2023, kessler_artemis_2022}, 
identifying and optimizing mobility methods on lunar granular terrain has become a major research effort in robotics.   
This problem is difficult because terrain dynamics and interactions during contact cannot be modeled easily due to terrain deformations, sinkage, and varying particle sizes.

This calls for approaches that jointly design the mechanism and the controller. Kresling origami suits this: a Kresling cell allows tuning force-displacement characteristics~\cite{kreslingSandwich2026} and couples axial compression and rotation, thereby enabling the structure itself to perform part of the gait. Kresling crawlers have been driven by motor-driven rotation~\cite{pagano2017}, sequenced by multistability~\cite{bhovadPeristalticLocomotionDigital2019} and actuated magnetically~\cite{ze2022}. To our knowledge, however, no Kresling locomotor has been designed for and tested on granular terrain.

Due to uncertain granular contact dynamics, a gait that is tuned in advance cannot work reliably. We design a Kresling crawler, whose structure provides the extension stroke while passively anchoring on the ground, and present a slip-aware adaptive controller. We hypothesize that this will allow the crawler to maintain positive speed on granular beds where a fixed gait tuned to a rigid floor stalls, thereby reducing transport cost.

This article makes three contributions: (i) extension of the analytical Kresling model accounting for crease stiffness; (ii)
 a tendon-driven Kresling locomotor and its gait design; (iii)
a slip-aware adaptive control law using on-board measurements.
We plan to validate the model and the control law experimentally, the latter on granular terrain.

We first describe the Kresling origami, its parameters, and develop a model accounting for crease stiffness in Sec.~\ref{sec:kresling}. Using Kresling modules, we present a locomotor design with its actuation and sensing setup in Sec.~\ref{sec:robot-design}, followed by the gait description and an adaptive slip-aware control law in Sec.~\ref{sec:gaitandcontrol}. In Sec.~\ref{sec:experimentalplan}, we describe the model and controller validation plan with preliminary locomotion results, followed by the conclusion in Sec.~\ref{sec:conclusion}.

\section{Kresling Structure and Modeling 
}
\label{sec:kresling}

In this section, we describe the defining parameters of the Kresling origami structure. We discuss the geometric design choices made for this locomotor and their influence on the force–displacement characteristics, as well as the modeling framework used to simulate the mechanical response of the Kresling structure under actuation.

The locomotor is built using Kresling structures, which consist of two parallel polygons connected by a set of rigid plates, folded along compliant edges to form a twisted polygonal prism. This arrangement allows for the structure to fold and twist under compression.

\begin{figure}
    \centering

    \begin{subfigure}[b]{0.67\linewidth}
    \includegraphics[width=1\linewidth]{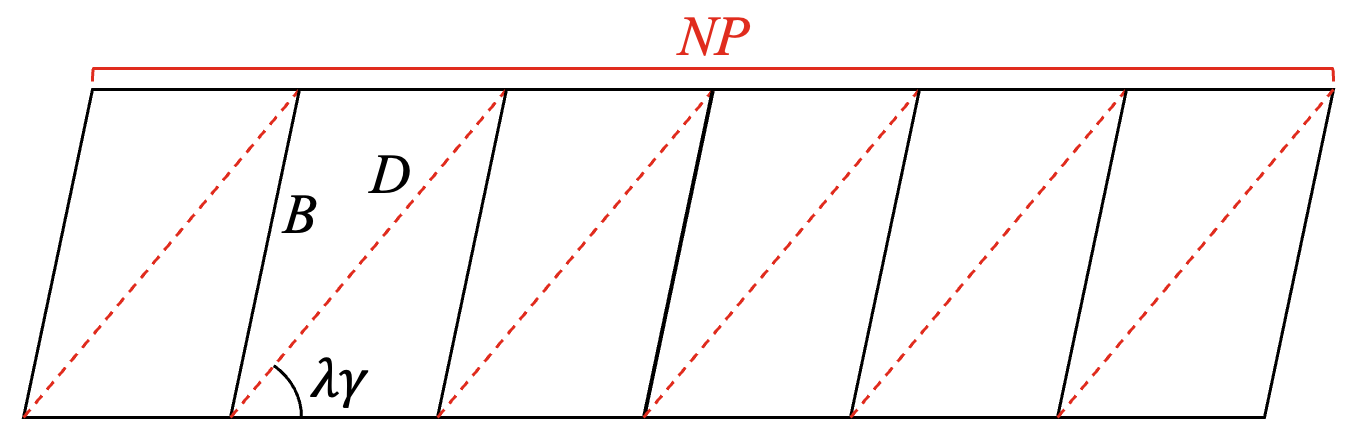}
    \caption{Unfolded Kresling}
    \label{fig:first}
    \end{subfigure}%
    \hfill
    \begin{subfigure}[b]{0.25\linewidth}
    \includegraphics[width=0.9\textwidth]{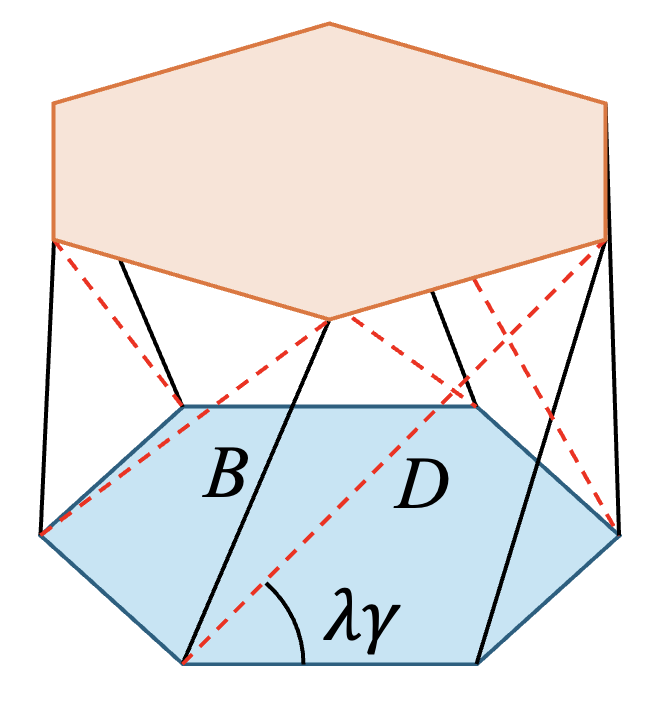}
    \caption{Folded Kresling}
    \label{fig:second}
    \end{subfigure}
    
    \caption{The geometry of a Kresling structure \cite{bhovadPeristalticLocomotionDigital2019} (a) For a Kresling, the mountain creases are defined by length $B$, and the valley creases are defined by length $D$. The angle between the creases is defined by $\lambda\gamma$. (b) Folded Kresling utilizing the two-dimensional geometry in the uncompressed state.
    }
    \label{fig:flat_kresling}
\end{figure}

The Kresling structure is defined by $N$, $P$, and $\lambda$,  which describe the number of sides of the face polygons, their side lengths, and the angle ratio respectively \cite{bhovadPeristalticLocomotionDigital2019}.

As shown in Fig.~\ref{fig:flat_kresling}, these parameters 
define the other Kresling parameters:
\begin{eqnarray}
\phi = \frac{\pi}{N}, \quad
R = \frac{0.5P}{\sin\phi}, \quad
\gamma = \frac{\pi}{2} - \phi, \\
D = 2R\cos(\gamma - \lambda\gamma), \\
B = \sqrt{P^2 + D^2 - 2PD\cos(\lambda\gamma)}.
\end{eqnarray}

The main motivator behind the selection of Kresling origami for the locomotor is that this structure can be tuned to have a specific energy curve for a given displacement~\cite{bhovadPeristalticLocomotionDigital2019, Kidambi_2020}. 
Adjustments to the above parameters can refine this behavior, and essentially customize the structure to an intended application. This enables the design of a bistable module that is stable at two different axial lengths.

\begin{figure}[t]
\centering
\def\n{6}          
\def\dz{32.2}      
\def\R{1.6}        
\def\H{2.3}        
\pgfmathsetmacro\step{360/\n}
\pgfmathtruncatemacro\nm{\n-1}
\colorlet{bot}{blue!75!black}\colorlet{top}{red!80!black}
\tikzset{abar/.style={black,densely dashed,line width=0.6pt},
         bbar/.style={gray,dashed,line width=0.5pt},
         back/.style={opacity=0.35},
         vtx/.style={circle,fill,inner sep=1.1pt}}
\begin{subfigure}[b]{0.4\linewidth}
\centering
\resizebox{\linewidth}{!}{%
\begin{tikzpicture}[font=\scriptsize,>={Latex[length=1.2mm]},
                    x={(1cm,0cm)},y={(0cm,0.45cm)},z={(0cm,1cm)}]
  \foreach \i in {0,...,\nm}{
    \pgfmathsetmacro\ta{-90+\i*\step}\pgfmathsetmacro\tb{\ta+\dz}
    \coordinate (A\i) at ({\R*cos(\ta)},{\R*sin(\ta)},0);
    \coordinate (B\i) at ({\R*cos(\tb)},{\R*sin(\tb)},\H);}
  \foreach \i in {0,...,\nm}{
    \pgfmathtruncatemacro\im{mod(\i+\nm,\n)}
    \pgfmathsetmacro\sa{sin(-90+\i*\step)+sin(-90+\i*\step+\dz)}
    \pgfmathsetmacro\sb{sin(-90+\im*\step)+sin(-90+\i*\step+\dz)}
    \ifdim\sa pt>0.2pt \draw[abar,back] (A\i)--(B\i); \else \draw[abar] (A\i)--(B\i); \fi
    \ifdim\sb pt>0.2pt \draw[bbar,back] (A\im)--(B\i); \else \draw[bbar] (A\im)--(B\i); \fi}
  \draw[bot,thick] (A0) \foreach \i in {1,...,\nm}{--(A\i)} -- cycle;
  \draw[top,thick] (B0) \foreach \i in {1,...,\nm}{--(B\i)} -- cycle;
  \foreach \i in {0,...,\nm}{\node[vtx,bot] at (A\i){}; \node[vtx,top] at (B\i){};}
  \coordinate (O) at (0,0,0); \coordinate (P) at (0,0,\H);
  \foreach \c/\col/\E in {O/bot/E,P/top/e}{
    \draw[->,\col] (\c) -- ++(0,0,0.45) node[left=-1pt]{$\vec{\E}_3$};
    \node[vtx,\col] at (\c){};}
  \node[bot,below left=-2pt] at (O) {$A_0$};
  \node[top,below left=-2pt] at (P) {$B_0$};
  \node[bot,below=1pt] at (A0) {$A_i$};
  \node[bot,below right=-1pt] at (A1) {$A_{i+1}$};
  \node[bot,below left=-1pt] at (A\nm) {$A_{i-1}$};
  \node[top,above left=-1pt] at (B0) {$B_i$};
  \node[top,above right=-1pt] at (B1) {$B_{i+1}$};
  \path (A1) -- node[pos=0.45,right=0pt]{$a_0$} (B1);
  \path (A\nm) -- node[pos=0.62,left=-1pt,gray!60!black]{$b_0$} (B0);
\end{tikzpicture}}
\caption{Perspective view}
\label{fig:truss-persp}
\end{subfigure}
\hfill
\begin{subfigure}[b]{0.49\linewidth}
\centering
\resizebox{\linewidth}{!}{%
\begin{tikzpicture}[font=\scriptsize,>={Latex[length=1.2mm]}]
  \foreach \i in {0,...,\nm}{
    \pgfmathsetmacro\ta{-90+\i*\step}\pgfmathsetmacro\tb{\ta+\dz}
    \coordinate (a\i) at ({\R*cos(\ta)},{\R*sin(\ta)});
    \coordinate (b\i) at ({\R*cos(\tb)},{\R*sin(\tb)});}
  \foreach \i in {0,...,\nm}{
    \pgfmathtruncatemacro\im{mod(\i+\nm,\n)}
    \draw[abar] (a\i)--(b\i); \draw[bbar,back] (a\im)--(b\i);}
  \draw[bot,thick] (a0) \foreach \i in {1,...,\nm}{--(a\i)} -- cycle;
  \draw[top,thick] (b0) \foreach \i in {1,...,\nm}{--(b\i)} -- cycle;
  \foreach \i in {0,...,\nm}{\node[vtx,bot] at (a\i){}; \node[vtx,top] at (b\i){};}
  \draw[bot,densely dotted,thick] (0,0) -- node[pos=0.45,left=-1pt,black]{$R_0$} (a0);
  \draw[top,densely dotted,thick] (0,0) -- node[pos=0.45,above right=-2pt,black]{$R_0$} (b0);
  \draw[->] (0,-1.1) arc[start angle=-90,end angle=-90+\dz,radius=1.1];
  \node at ({0.92*cos(-90+\dz/2)},{0.92*sin(-90+\dz/2)}) {$\delta_0$};
  \draw[->] (0,0) -- ({0.45*cos(135)},{0.45*sin(135)}) node[above left=-2pt]{$\vec e_1{=}\vec E_1$};
  \draw[->] (0,0) -- ({0.45*cos(45)},{0.45*sin(45)}) node[above right=-2pt]{$\vec e_2{=}\vec E_2$};
  \node[bot,below=1pt] at (a0) {$A_i$};
  \node[bot,right] at (a1) {$A_{i+1}$};
  \node[bot,left] at (a\nm) {$A_{i-1}$};
  \node[top,below right=-1pt] at (b0) {$B_i$};
  \node[top,right] at (b1) {$B_{i+1}$};
  \node[top,below left=-1pt] at (b\nm) {$B_{i-1}$};
\end{tikzpicture}}
\caption{Top view}
\label{fig:truss-top}
\end{subfigure}
\caption{Truss Model \cite{Kidambi_2020}. (a) Bottom polygon $A_i$ (blue) and top polygon $B_i$ (red), joined by vertical bars $a_i$ and diagonal bars $b_i$. (b) Both polygons have circumradius $R_0$, and the top is twisted by $\delta_0$.}
\label{fig:truss}
\end{figure}
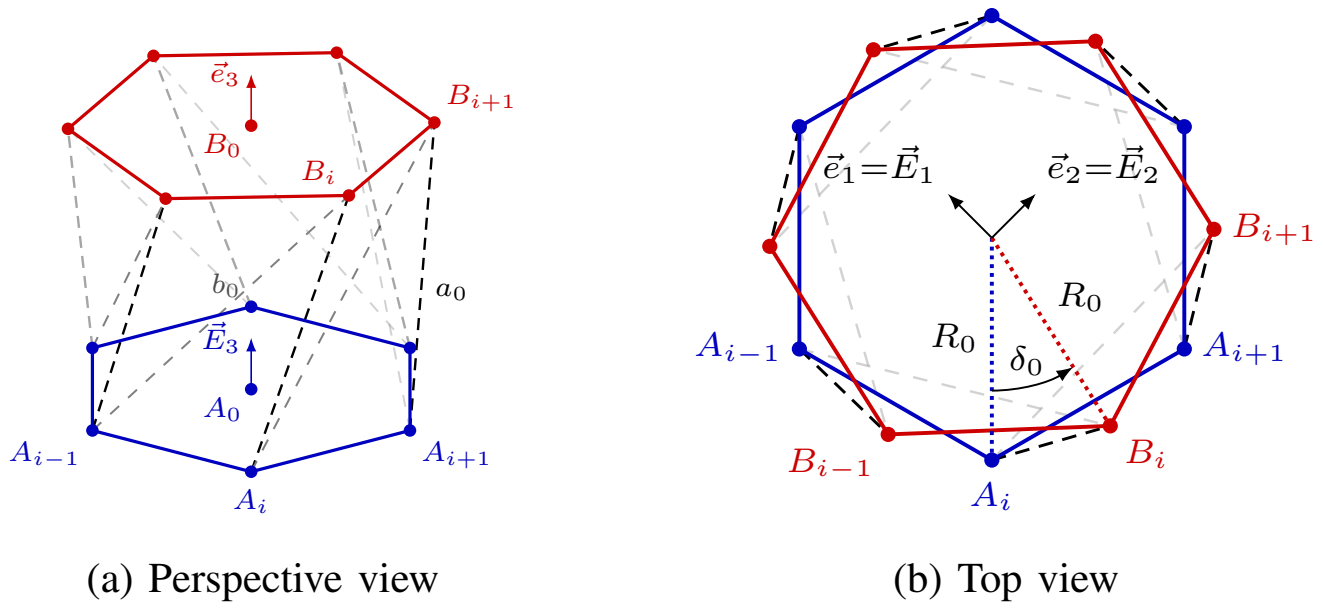

Existing analytical models \cite{Kidambi_2020} for Kreslings are built around two rigid polygons connected by truss members, each along a crease of the Kresling structure. All the system's elasticity comes from these members, and the panels are not included in the model. The setup is shown in Fig.~\ref{fig:truss}, where the bottom and top nodes are defined by $A_i$ and $B_i$. The truss members representing the mountain and valley creases are defined by initial lengths $a_0$ and $b_0$.

The stiffness of the truss members
representing the mountain and valley creases are defined by $k_a$ and $k_b$, and the ratio between them, $r_k$, is defined by ${k_b}/{k_a}$. The internal energy of the truss model can thus be described by the following equation:
\begin{equation}
U_{truss} = \frac{1}{2} \sum_{i=1}^{N}[(|B_i-A_i|-a_0)^2+r_k(|B_{i+1}-A_i|-b_0)^2]
\end{equation}

This model~\cite{Kidambi_2020} does not account for crease-folding stiffness, which
is a significant factor in how well a Kresling module can compress. As the structure contracts, the crease-folding stiffness dictates the force required to compress. In addition, it is the relative high stiffness of the panels combined with the lower bending stiffness of the creases that gives the Kresling structure its shape and properties. 

To address this, we propose that a torsional spring with stiffness $k_f$ is added to each fold line with units of torque per unit crease length per radian. 
The angle of the hinge was defined by $\rho$, and the initial angle is defined by $\rho_{rest}$. As such, the total internal energy can then be described by:
\begin{equation}
U_{fold} = \frac{1}{2} k_f \sum_{i=1}^{4N} L(\rho-\rho_{rest})^2
\end{equation}
\begin{equation}
U = U_{truss} + U_{fold}
\end{equation}

Here, the $4N$ is defined by the total number of hinges in the Kresling structure and the $L$ is defined by the initial length of each hinge. The assumption is made that the truss elements do not change length significantly during expansion and contraction.

\begin{figure}[t]
\centering
\includegraphics[width=0.8\linewidth]{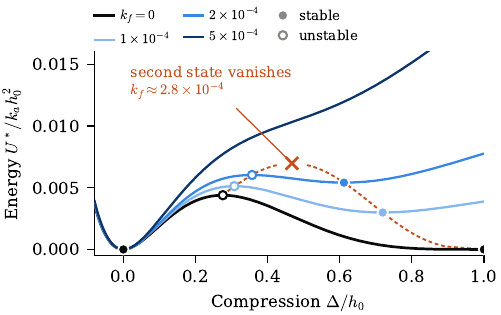}
\caption{Minimum energy $U^*$ against compression $\Delta=h_0-h$ for a Kresling cell ($N=6$, $P=48.14$\,mm, $\lambda=0.732$; $h_0=61.2$\,mm), for crease stiffness $k_f$ in units of $k_a h_0$. As $k_f$ rises, the second stable state moves toward the extended state until it merges with the barrier (red dashes) at $k_f\approx2.8\times10^{-4}$, leaving the cell monostable.
}
\label{fig:mujoco_results}
\end{figure}

As shown in Fig.~\ref{fig:mujoco_results}, this model enables representation of both mono-stable and bi-stable behaviors for the same geometric configuration by varying the crease stiffness parameter, $k_f$. This enables modeling of additively manufactured Kresling's bi-stability, which depends not just on geometric properties, but also on their thickness. Additionally, this allows us to model a Kresling with sufficient push-back force to keep the tendons taut and pull the robot forward, as described in Sec.~\ref{sec:gaitandcontrol}. 

\section{Robot Design and Sensing}
\label{sec:robot-design}
In this section, we go over the robot's design, including specifics on actuators, sensors, and design decisions. We combine four Kresling modules into two linear modules with tendon-driven actuation, as shown in Fig.~\ref{fig:design}.
\subsection{Robot Design}

\begin{figure}[t]
    \centering
    \begin{subfigure}[b]{0.95\linewidth}
        \centering
        \includegraphics[width=\linewidth]{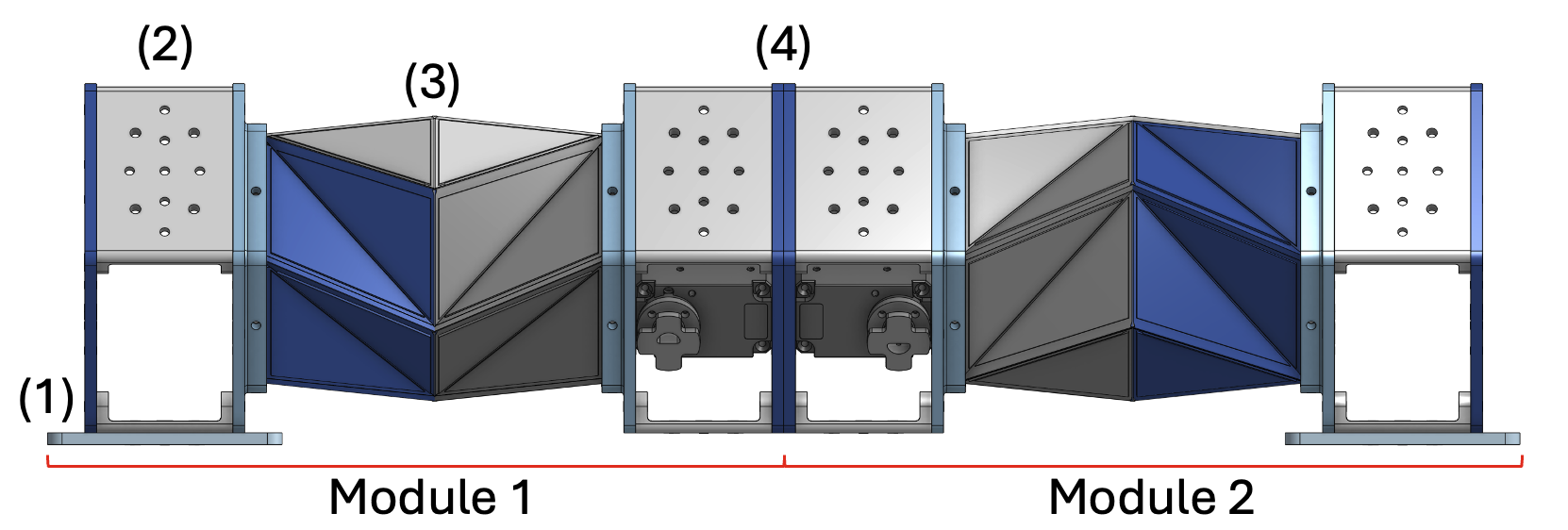}
        \caption{Locomotor}
        \label{fig:locomotor}
    \end{subfigure}
    \hfill
    \begin{subfigure}[b]{0.70\linewidth}
        \centering
        \includegraphics[width=\linewidth]{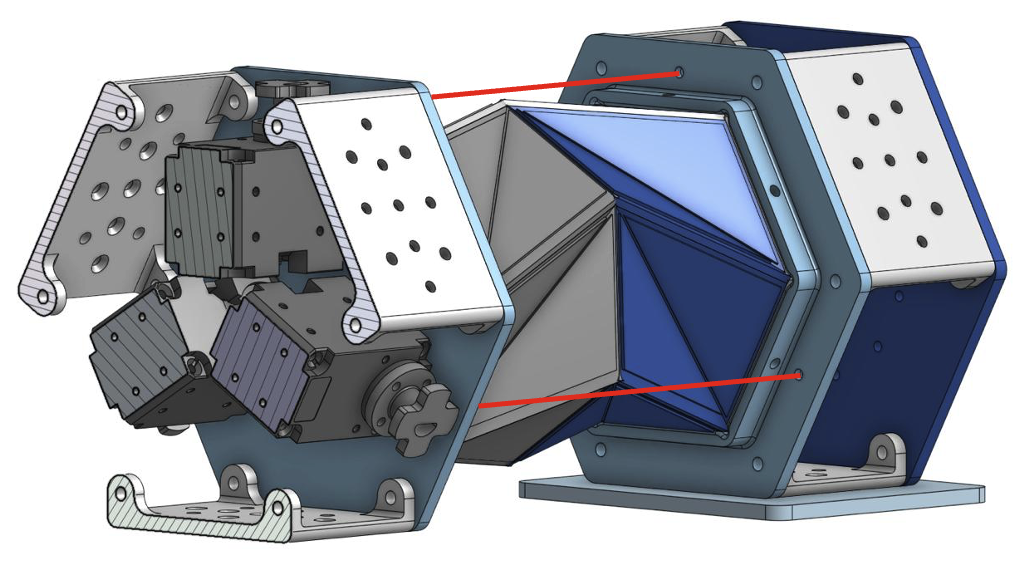}
        \caption{Motor configuration of one module}
        \label{fig:motors}
    \end{subfigure}
    \caption{Locomotor design. (a) Structural parts: (1) contact pads; (2) end half-hubs capping the Kresling modules; (3) linear Kresling modules; (4) main hub with six motors. Tendons and electronics are not shown. (b) Motors of one module, with tendon paths in red; the motors are daisy-chained to the control board.}
    \label{fig:design}
\end{figure}

The locomotor is a five-part design built around the Kresling structure. The design comprises of two linear Kresling modules, one main motor hub, two half-hubs on each robot end, two pads for ground contact, and a control stack. The full locomotor is shown in Figure \ref{fig:locomotor}.

To achieve pure axial compression and extension, two individual mono-stable Kresling modules with opposing chirality are combined into a linear module. The opposing Kresling modules cancel out the twisting motion during compression and enable purely axial translation. 

The module used for the locomotor was resin-printed at 1.68 millimeters thick on a Formlabs Form 4 using Flexible Resin V1.1. This material and manufacturing process enabled quick prototyping and testing. The parameters chosen are listed in Table \ref{tab:kresling_parameters}. The Kresling design can compress under tendon loading while providing sufficient spring-back force to drive forward locomotion.
\begin{table}[t]
\caption{Locomotor Kresling Module Parameters}
\label{tab:kresling_parameters}
\centering
\begin{tabular}{lcc}
\hline
\textbf{Parameter} & \textbf{Symbol} & \textbf{Value} \\
\hline
Number of Sides & $N$ & 6 \\
Length of Sides & $P$ & 48.14 mm \\
Angle Ratio & $\lambda$ & 0.732 \\
Kresling Thickness & $t$ & 1.68 mm \\
\hline
\end{tabular}
\end{table}
The locomotor design consists of two identical halves, each containing a linear module with connector hubs at the ends. Each half contains three DYNAMIXEL XL430-W250-T motors, each directly driving a $10$mm winch with fishing line spooled. These lines act as tendons, controlling the expansion and contraction of the Kresling modules.  The motor configuration is shown in Fig.~\ref{fig:motors}. 

The spring-back force of the Kresling pushes back on the hubs when the tendons are released, allowing for stable contraction and expansion of each module. 
This design allows for a three-stage gait, as described in Fig.~\ref{fig:gait}.

\subsection{Electronics and Sensing}

A Raspberry Pi 5 runs the controller for the locomotor. It sends commands to the six DYNAMIXEL XL430-W250-T winch motors through a ROBOTIS U2D2, a USB-to-TTL converter that drives the motors' half-duplex serial bus using DYNAMIXEL Protocol 2.0. The U2D2 sits on a power hub board that powers the bus through an external Li-ion battery.

The controller uses three on-board signal inputs: winch angle, string tension, and hub motion. Each DYNAMIXEL motor is equipped with a 12-bit absolute magnetic encoder that gives the current angle position, which can be converted to string length using the winch diameter. Each motor also reports a load signal as a fraction of its rated torque, which is inferred from the drive current and not a torque measurement. Dividing by the spool radius gives the string tension only up to the gearbox friction and a per-motor offset. It is reliable for comparing the two strings, but not as an absolute force. In addition, an IMU on the hub measures the acceleration and angular rate.

\section{Gait and Control}
\label{sec:gaitandcontrol}
In this section, the design of the three-stage gait for the robot's locomotion is described and the gait parameters are defined, establishing a trade-off between velocity and transport cost.
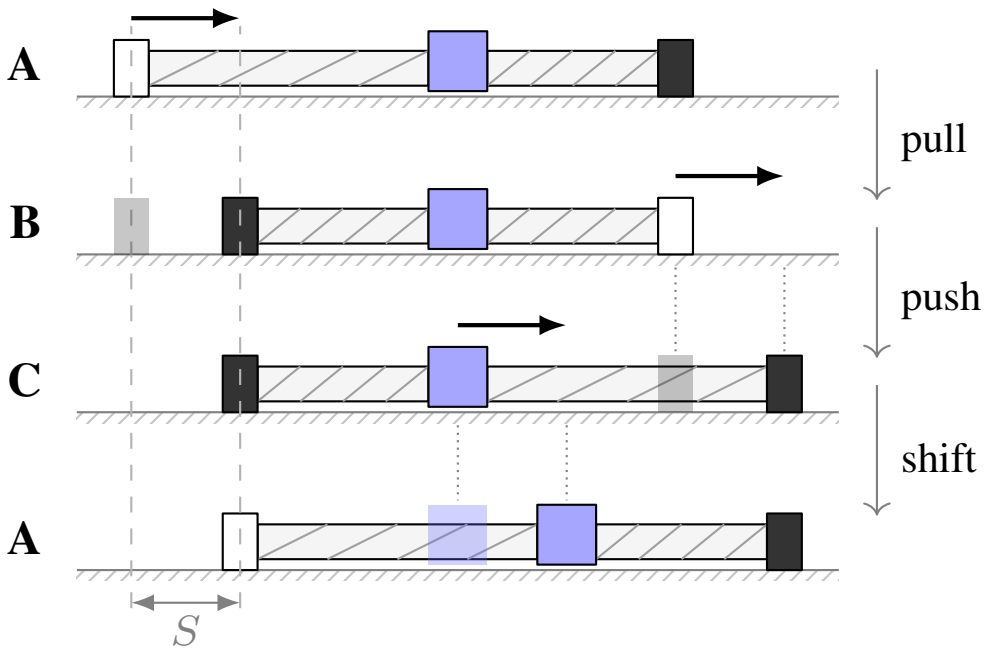
\begin{figure}[t]
\centering
\begin{tikzpicture}[x=0.72cm,y=0.72cm,font=\footnotesize,line join=round,
  free/.style={draw,fill=white},
  anch/.style={draw,fill=black!80},
  move/.style={-{Latex[length=1.8mm]},thick,preaction={draw=white,line width=3pt,-}},
  ghost/.style={draw=none,fill=black,fill opacity=0.22},
  trace/.style={gray,densely dotted}]
  \def\pw{0.16}\def\hw{0.27}
  \newcommand{\kres}[3]{%
    \draw[fill=gray!8] (#1,#3+0.1) rectangle (#2,#3+0.42);
    \foreach \i in {0,1,2,3}{\draw[gray!75] ({(#1)+\i*((#2)-(#1))/4},#3+0.1) -- ({(#1)+(\i+1)*((#2)-(#1))/4},#3+0.42);}}
  \newcommand{\robot}[6]{%
    \fill[pattern=north east lines,pattern color=gray!45] (-0.5,#1-0.1) rectangle (6.5,#1);
    \draw[gray] (-0.5,#1) -- (6.5,#1);
    \kres{#2+\pw}{#3-\hw}{#1}\kres{#3+\hw}{#4-\pw}{#1}
    \draw[#5] (#2-\pw,#1) rectangle (#2+\pw,#1+0.52);
    \draw[#6] (#4-\pw,#1) rectangle (#4+\pw,#1+0.52);
    \draw[fill=blue!35] (#3-\hw,#1+0.05) rectangle (#3+\hw,#1+0.6);}
  \robot{4.35}{0}{3}{5}{free}{anch}
  \robot{2.9}{1}{3}{5}{anch}{free}
  \robot{1.45}{1}{3}{6}{anch}{anch}
  \robot{0}{1}{4}{6}{free}{anch}
  \draw[gray!60,dashed] (0,-0.35) -- (0,5.0); \draw[gray!60,dashed] (1,-0.35) -- (1,5.0);
  \draw[{Latex[length=1.5mm]}-{Latex[length=1.5mm]},gray] (0,-0.3) -- node[below=-1pt]{$S$} (1,-0.3);
  \draw[ghost] (-\pw,2.9) rectangle (\pw,2.9+0.52);
  \draw[ghost] (5-\pw,1.45) rectangle (5+\pw,1.45+0.52);
  \foreach \x in {5,6}{\draw[trace] (\x,2.9-0.12) -- (\x,1.45+0.56);}
  \draw[ghost,fill=blue!60,fill opacity=0.3] (3-\hw,0.05) rectangle (3+\hw,0.6);
  \foreach \x in {3,4}{\draw[trace] (\x,1.45-0.12) -- (\x,0.64);}
  \foreach \y/\s in {4.35/A,2.9/B,1.45/C,0/A}{\node[font=\small\bfseries,anchor=east] at (-0.65,\y+0.3) {\s};}
  \draw[move] (0,4.35+0.72) -- (1,4.35+0.72);
  \draw[move] (5,2.9+0.72) -- (6,2.9+0.72);
  \draw[move] (3,1.45+0.8) -- (4,1.45+0.8);
  \foreach \y/\p in {4.35/pull,2.9/push,1.45/shift}{
    \draw[->,gray] (6.85,\y+0.25) -- (6.85,\y-0.95);
    \node[anchor=west] at (6.9,\y-0.42) {\p};}
\end{tikzpicture}
\caption{The load-shifting gait. The rows show the three stages (A, B, C) and the corresponding three transition phases (pull, push, shift). The central blue hub carries most of the mass and anchors the nearest pad, which is marked in black. After one cycle, the locomotor ideally moves one stride $S$ ahead.}
\label{fig:gait}
\end{figure}
\subsection{Three-stage Gait}
As shown in Fig.~\ref{fig:gait}, gait consists of three stages joined by three winch phases. The pad nearer to the hub carries more weight, so it anchors.
\begin{itemize}
\item \textbf{Stage A:} the front Kresling is contracted, the rear is expanded, and thus the hub sits closer to the front pad.
\item \textbf{Pull (A$\to$B):} front pad anchors while rear winch rolls in a stroke $S$, dragging the rear pad forward.
\item \textbf{Stage B:} both Kreslings contracted.
\item \textbf{Push (B$\to$C):} front winch pays out $S$ and the creases extends the front Kresling. Hub is now nearer the rear pad, which anchors.
\item \textbf{Stage C:} rear contracted, front expanded.
\item \textbf{Shift (C$\to$A):} rear winch pays out while front winch rolls in by the same amount; the hub moves forward over still pads and the robot is back in stage A, one stride $S$ ahead.
\end{itemize}
This gait can be run in reverse order (A$\to$C$\to$B) to achieve backward locomotion, following the same reasoning as above.

Table~\ref{tab:gait} lists the gait parameters which define locomotion speed and transport energy cost. The parameters are set using either the reduced-order model, or an adaptive law as descibed in the later subsections.

\begin{table}[t]
\centering
\caption{Gait parameters.}
\label{tab:gait}
\footnotesize
\setlength{\tabcolsep}{4pt}
\begin{tabular}{@{}lll@{}}
\hline
Symbol & Meaning & Set by \\
\hline
$\lfe,\ \lre$     & Front/rear expanded length   & Fixed: full extension \\
$\lfc$            & Front contracted length      & Fixed: full contraction \\
$\lrc$ ($\rho_B$) & Rear length at end of pull   & Adapted: $\rho_B>\rho^*$ \\
$a_p$             & Pull acceleration            & Adapted: \eqref{eq:a-max} \\
$\aw$             & Push/shift acceleration      & Fixed: anchors hold \\
$\vw$             & Winch top speed              & Adapted: \eqref{eq:J} \\
$d$               & Direction ($\pm1$)           & commanded \\
\hline
\end{tabular}
\end{table}

\providecommand{\lfe}{\ell_f^{\mathrm{e}}}\providecommand{\lfc}{\ell_f^{\mathrm{c}}}
\providecommand{\lre}{\ell_r^{\mathrm{e}}}\providecommand{\lrc}{\ell_r^{\mathrm{c}}}
\providecommand{\aw}{a_w}\providecommand{\vw}{v_w}

\subsection{Reduced-Order Locomotion Dynamics and Slip Analysis}
\label{sec:rod}
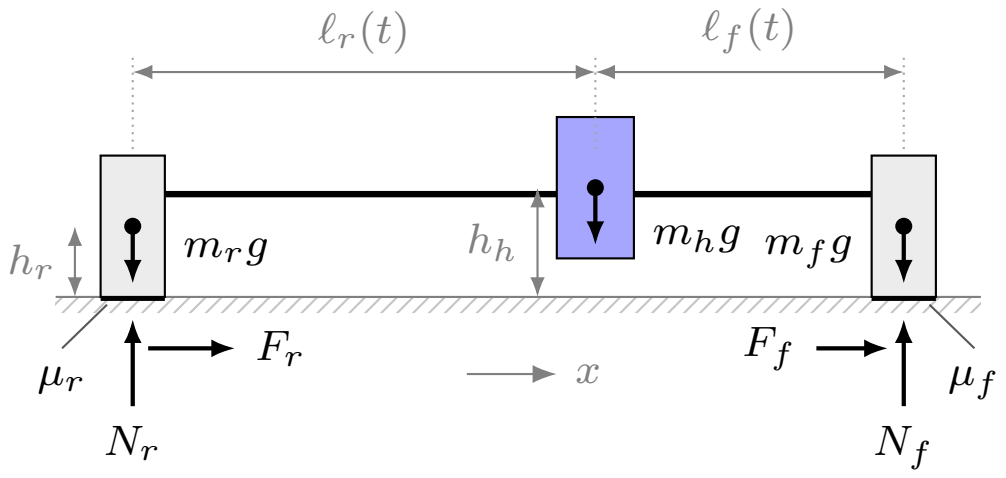
\begin{figure}[t]
\centering
\begin{tikzpicture}[x=0.85cm,y=0.85cm,font=\footnotesize,>={Latex[length=1.6mm]},
  pad/.style={draw,fill=gray!15},
  frc/.style={->,thick},
  dim/.style={gray,{Latex[length=1.3mm]}-{Latex[length=1.3mm]}}]
  \fill[pattern=north east lines,pattern color=gray!45] (-0.6,-0.12) rectangle (6.6,0);
  \draw[gray] (-0.6,0) -- (6.6,0);
  \draw[line width=1.5pt] (-0.25,0) -- (0.25,0);
  \draw[line width=1.5pt] (5.75,0) -- (6.25,0);
  \draw[gray!70!black] (-0.2,-0.06) -- (-0.55,-0.4) node[below,black]{$\mu_r$};
  \draw[gray!70!black] (6.2,-0.06) -- (6.55,-0.4) node[below,black]{$\mu_f$};
  \draw[pad] (-0.25,0) rectangle (0.25,1.1);
  \draw[pad] (5.75,0) rectangle (6.25,1.1);
  \draw[fill=blue!35] (3.3,0.3) rectangle (3.9,1.4);
  \draw[very thick] (0.25,0.8) -- (3.3,0.8);  \draw[very thick] (3.9,0.8) -- (5.75,0.8);
  \foreach \x/\y/\m in {0/0.55/r,3.6/0.85/h,6/0.55/f}{
    \fill (\x,\y) circle (1.6pt);
    \draw[frc] (\x,\y) -- (\x,\y-0.45);}
  \node[right] at (0.25,0.35) {$m_r g$};
  \node[right] at (3.9,0.45) {$m_h g$};
  \node[left] at (5.75,0.35) {$m_f g$};
  \draw[dim] (0,1.75) -- node[above]{$\ell_r(t)$} (3.6,1.75);
  \draw[dim] (3.6,1.75) -- node[above]{$\ell_f(t)$} (6,1.75);
  \foreach \x in {0,3.6,6}{\draw[gray!70,densely dotted] (\x,1.15) -- (\x,1.9);}
  \draw[frc] (0,-0.85) -- (0,-0.17) node[pos=0,below]{$N_r$};
  \draw[frc] (6,-0.85) -- (6,-0.17) node[pos=0,below]{$N_f$};
  \draw[frc] (0.12,-0.4) -- (0.8,-0.4) node[right]{$F_r$};
  \draw[frc] (5.32,-0.4) -- (5.88,-0.4) node[pos=0,left]{$F_f$};
  \draw[dim] (-0.45,0) -- node[left]{$h_r$} (-0.45,0.55);
  \draw[dim] (3.15,0) -- node[left]{$h_h$} (3.15,0.85);
  \draw[->,gray] (2.6,-0.6) -- (3.3,-0.6) node[right]{$x$};
\end{tikzpicture}
\caption{Rod model: three lumped masses joined by rods whose lengths follow the winches. Ground acts only on the pads.}
\label{fig:rod}
\end{figure}

To reason about the gait parameters, we develop a simple model consisting of three lumped masses on a line (Fig.~\ref{fig:rod}a): rear pad $m_r$, hub $m_h$, and front pad $m_f$, with $M=m_r+m_h+m_f$ and heights $h_i$. The front (rear) Kresling length is denoted by $\ell_f(t)$ ($\ell_r(t)$) and modeled as a rod. The rear pad position is $x_r$ with the robot length $L=\ell_r+\ell_f$. 
From Newton's 2nd law of motion, we obtain:
\begin{gather}
M\ddot x_r+(m_h+m_f)\,\ddot\ell_r+m_f\,\ddot\ell_f=F_r+F_f, \label{eq:rod-mom}\\
N_f=\frac{g\,(m_h\ell_r+m_f L)-\sum_i m_i h_i\ddot x_i}{L},\\ N_r=Mg-N_f, \label{eq:rod-normal}
\end{gather}
with $N_i, F_i$  being the normal reaction and Coulomb friction forces on the pads, and under the assumption of equal static and kinetic friction coefficients ($\mu_i$) but different across the pads.

At rest, the front pad carries the fraction
\begin{equation}
\rho=\frac{N_f}{Mg}=\frac{1}{M}\Big(m_f+m_h\frac{\ell_r}{L}\Big)
\label{eq:rho}
\end{equation}
of the weight. The front pad remains anchored when $\mu_f N_f \ge \mu_r N_r$; this is the same as $\rho\ge\rho^*$, while the rear pad is anchored when $\rho\le\rho^*$, where $\rho^*:=r/(1+r)$ and friction ratio $r:=\mu_r/\mu_f$. 

\textbf{Large acceleration causes early slip.} During the pull phase, the rear pad is accelerated at $\aw$, i.e., $\ddot x_r = \aw$, and the normal reaction on the front decreases \eqref{eq:rod-normal}. Therefore, the front pad holds only while 
\begin{equation}
\aw\le\frac{Mg\,\big[\mu_f\rho-\mu_r(1-\rho)\big]}{m_r\big[1+(\mu_f+\mu_r)h_r/L\big]}:
\label{eq:a-max}
\end{equation}
The bound vanishes as $\rho\to\rho^*$. $\vw$ does not appear; it only sets the cycle time.

\textbf{Stop pull when slip starts.} When the rear pad approaches the central hub, $\ell_r/L$ and $\rho$ fall. Therefore, once $\rho$ crosses $\rho^*$, the front begins to slide back. Let $\rho_B$ denote the value at stage B.

\textbf{Push as far as possible.} As the front extends, this lowers $\rho$, the rear anchor gets safer as the push proceeds. The next stage is shifting the hub, and having more space to move ahead helps; hence, the extension up to $\lfe$ is kept.

\textbf{Shift as far as possible.} During shift, total length $L$ remains constant and $\ell_r$ grows as $\ell_f$ shrinks. The model \eqref{eq:rod-mom} reduces to $m_h\ddot\ell_r=F_r+F_f$. Both pads stick for $\aw$ up to at least $\min(\mu_r, \mu_f) Mg/m_h$.
A longer shift raises $\rho$ for the next pull, so it should use the full $s=\min(\lre-\lrc,\,\lfe-\lfc)$, which is also the ideal stride.

These rules fix four of the seven continuous parameters in Table~\ref{tab:gait} regardless of the floor. The remaining three $\theta=(\rho_B,a_p,\vw)$ depend on the unknown $\mu_r$ and $\mu_f$ or on the energy trade-off.

\subsection{Slip-aware adaptive control}
\label{sec:adaptive}

Based on the sensor measurements, different values are estimated and used to update the control parameters $\theta=(\rho_B,a_p,\vw)$ to maximize the following objective function:
\begin{equation}
J_k = v_k - \lambda\,E_k/t_k,\qquad v_k=\Delta x_k/t_k,
\label{eq:J}
\end{equation}
where $\Delta x_k$, $t_k$ and $E_k$ are the progress, period and positive winch work of cycle $k$, subject to a peak-tension limit. The weight $\lambda$ (mm/J) is chosen so that $\lambda E_k<\Delta x_k$ on the worst floor measured, so walking always beats stopping.

\subsection{Sensing and estimation}
\label{sec:estimation}

Three on-board signals feed the controller: winch encoders, string tension, and a hub IMU.

\textbf{Work.} $E_k=\sum_j\int\max(0,F_j\dot u_j)\,dt$ over both halves, from string tension $F_j$ and encoder rate $\dot u_j$; the motors cannot regenerate.

\textbf{Hub position.} Double-integrating the gravity-compensated hub acceleration over a phase gives the hub displacement $\Delta x_h$. Each phase ends with a 0.15\,s pause in which the hub is at rest, so its velocity is reset and the sensor biases are re-estimated via a standard zero-velocity update~\cite{foxlin1996}, and drift builds up only within a single phase.

\textbf{Pad slip.} The encoders give the Kresling lengths $\ell_r$ and $\ell_f$, so, as in the rod model, the pad displacements over a phase follow from the hub's:
\begin{equation}
\Delta x_r=\Delta x_h-\Delta\ell_r,\qquad \Delta x_f=\Delta x_h+\Delta\ell_f.
\label{eq:pad-slip}
\end{equation}
The displacement of the pad that should anchor is its slip: the front pad in the pull, the rear pad in the push, and both in the shift.

\textbf{Friction ratio.} The rear length $\ell_r^*$ at which the IMU sees the front pad start to slide in the pull gives $\rho^*$ through \eqref{eq:rho}, and so $\hat r=\rho^*/(1-\rho^*)$.

\textbf{Anchor force.} In the pull, the trailing string tension minus the calibrated crease push, $X_A=F_{\mathrm{trail}}-F_c(u)$, estimates the sliding pad's friction and flags floor changes.

\subsection{Layered controller}
\label{sec:layers}
\begin{figure}[t]
\centering
\begin{tikzpicture}[scale=0.95,transform shape,font=\scriptsize,>={Latex[length=1.3mm]},
  blk/.style={draw,rounded corners=1.5pt,align=center,inner sep=3pt,minimum height=0.55cm},
  sen/.style={blk,fill=gray!12,font=\tiny,inner sep=3pt,minimum height=0.4cm},
  lab/.style={font=\tiny,inner sep=1.5pt}]
  \node[blk] (gen) at (-0.15,0) {Profile\\Generator};
  \node[blk] (l0) at (2.45,0) {L0 Reflex};
  \node[draw,rounded corners=1.5pt,minimum width=3.4cm,minimum height=1.15cm] (rob) at (5.85,0) {};
  \node[anchor=north,inner sep=2pt] at (rob.north) {Robot on Unknown Terrain};
  \begin{scope}[shift={(rob.south)},yshift=0.06cm]
    \fill[pattern=north east lines,pattern color=gray!60] (-1.3,0) rectangle (1.3,0.1);
    \draw[gray] (-1.3,0.1) -- (1.3,0.1);
    \foreach \a/\b in {-1.0/-0.2,0.15/0.95}{
      \draw[fill=orange!15] (\a,0.2) rectangle (\b,0.5);
      \foreach \j in {0,1,2,3}{\draw[orange!60!black,very thin]
        ({\a+\j*(\b-\a)/4},0.2) -- ({\a+(\j+1)*(\b-\a)/4},0.5);}}
    \draw[fill=black!70] (-1.15,0.1) rectangle (-1.0,0.55);
    \draw[fill=black!70] (0.95,0.1) rectangle (1.1,0.55);
    \draw[fill=blue!35] (-0.2,0.15) rectangle (0.15,0.6);
  \end{scope}
  \node[sen] (imu) at (4.7,-1.0) {IMU};
  \node[sen] (enc) at (5.85,-1.0) {Encoders};
  \node[sen] (ten) at (7.0,-1.0) {Tension};
  \node[blk] (l2) at (-0.15,-1.95) {L2 Optimiser\\$\theta=(\rho_B,a_p,v_w)$};
  \node[blk] (l3) at (2.5,-1.95) {L3 Supervisor\\Direction $d$};
  \node[blk,fill=blue!10] (l1) at (5.85,-1.95) {L1 Estimator\\$\Delta x_k,E_k,J_k$, Slip, $\hat r,X_A$};
  \draw[->] (gen) -- node[lab,above]{Refs.} (l0);
  \draw[->] (l0) -- node[lab,above]{Winch} (rob);
  \foreach \s in {imu,enc,ten}{
    \draw[->] (rob.south -| \s.north) -- (\s.north);
    \draw[->] (\s.south) -- (l1.north -| \s.south);}
  \draw[->] (imu.west) -| node[lab,pos=0.25,above]{Slip Rate} (l0.south);
  \draw[->] (l1.west) -- node[lab,above]{$\hat r$, $X_A$} (l3.east);
  \draw[->] (l3.west) -- node[lab,above]{$d$} (l2.east);
  \draw[->] (l1.south) -- ++(0,-0.25) -| node[lab,pos=0.25,below]{$J_k$} (l2.south);
  \draw[->] (l2.north) -- node[lab,right]{$\theta$, $d$} (gen.south);
\end{tikzpicture}
\caption{Slip-aware control loop. Profile generator turns $(\theta,d)$ into winch references; L0 reacts to slip within a phase; L1 estimates progress from sensor data; L2 tunes gait parameters $\theta$ to maximize $J_k$; L3 sets direction of motion.}
\label{fig:ctrl}
\end{figure}
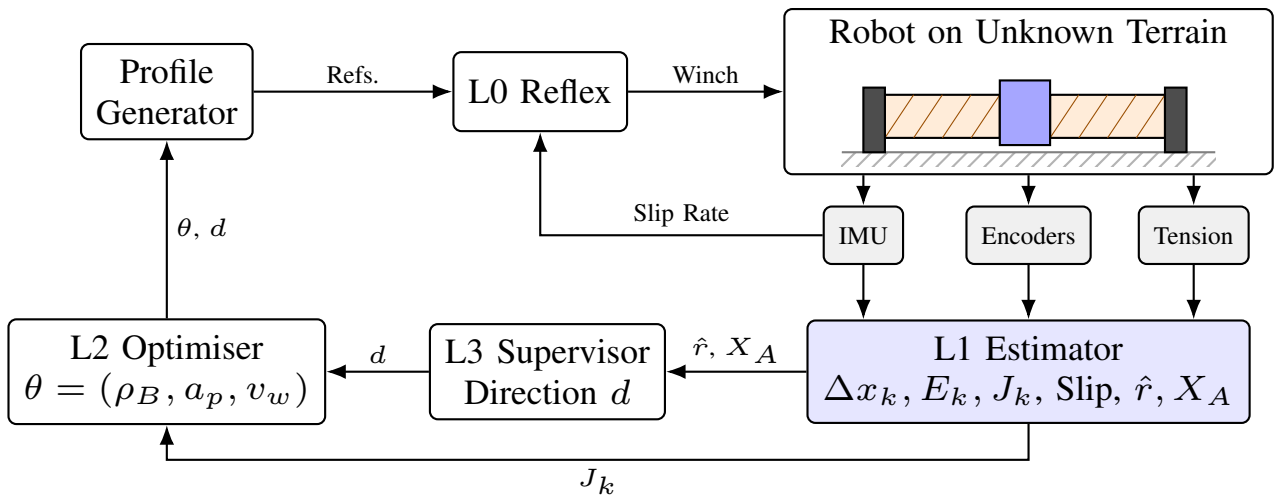

The layered controller is summarized in Fig.~\ref{fig:ctrl}, which includes a \emph{profile generator} that maps gait parameters $(\theta,d)$ to winch reference trajectories and switches between phases. Four layers adjust this at different rates: L0 runs within the phase, L1 estimates parameters in each cycle, L2 tunes $\theta$ across cycles, and L3 sets the direction of locomotion.

\textbf{L0 reflex.} If the anchor pad slips during an acceleration ramp, as in  \eqref{eq:a-max}, the slip is inertial and can be corrected by lowering the acceleration for the rest of the ramp. However, if it happens during constant winch speed, the slip is geometric and $\rho$ has fallen below $\rho^*$. After a slip threshold $s_0$, L0 ends this phase,  and logs $\ell_r^*$ and starts the push.

\textbf{L1 estimator.} This layer computes $\Delta x_k$, $E_k$, $J_k$, the slip of each pad, $X_A$ and a running median of $\hat r$.

\textbf{L2 optimizer.} This layer scales the $n$ active parameters, $(\rho_B,\log a_p)$ and $\vw$ when $\lambda>0$, to $z\in[0,1]^n$, starting from $\rho_B$ just above $\hat\rho^*$ and $a_p$ below \eqref{eq:a-max}. It cycles through the coordinates in turn. For coordinate $i$ it runs $n_p$ scored cycles at $z+\epsilon e_i$ and at $z-\epsilon e_i$, each block preceded by one unscored cycle to clear slip left by the previous setting, and steps
\begin{equation}
z_i\leftarrow\Pi_{[0,1]}\Big(z_i+\eta\,\mathrm{sign}(J^+-J^-)\tanh\frac{|J^+-J^-|}{2\sigma_J}\Big).
\label{eq:l2}
\end{equation}
Here $J^\pm$ is the mean score \eqref{eq:J} over the cycles at $z\pm\epsilon e_i$, $\sigma_J$ the cycle-to-cycle noise of $J$, $\eta$ the step and $\Pi_{[0,1]}$ clipping. Since $J^+-J^-\approx2\epsilon\,\partial J/\partial z_i$ with noise $\sigma_J\sqrt{2/n_p}$, the step has the sign of the gradient with probability $\Phi\big(\epsilon\,|\partial J/\partial z_i|\sqrt{2n_p}/\sigma_J\big)$, which grows with $\epsilon$ and $n_p$. The $\tanh$ factor makes steps small when the difference is within the noise, so a wrongly signed step costs little. $\epsilon$ and $\eta$ decay with each sweep to a floor, so L2 keeps tracking drift. This is a normalised, coordinate-wise Kiefer--Wolfowitz scheme~\cite{kiefer1952stochastic}.

\textbf{L3 supervisor.} This layer sets the direction and walks forward when $\hat r<1$, so that the pull keeps $\rho\ge\rho^*$, and reverses otherwise, with hysteresis. Before $\hat r$ is available it reverses after repeated cycles of large anchor slip. A jump in $X_A$ marks a new floor and restarts L2 and L3. If the task fixes the direction of travel, L3 stops instead of reversing.

\section{Experimental Plan \& Preliminary Results}
\begin{figure}
    \centering
    \includegraphics[width=1\linewidth]{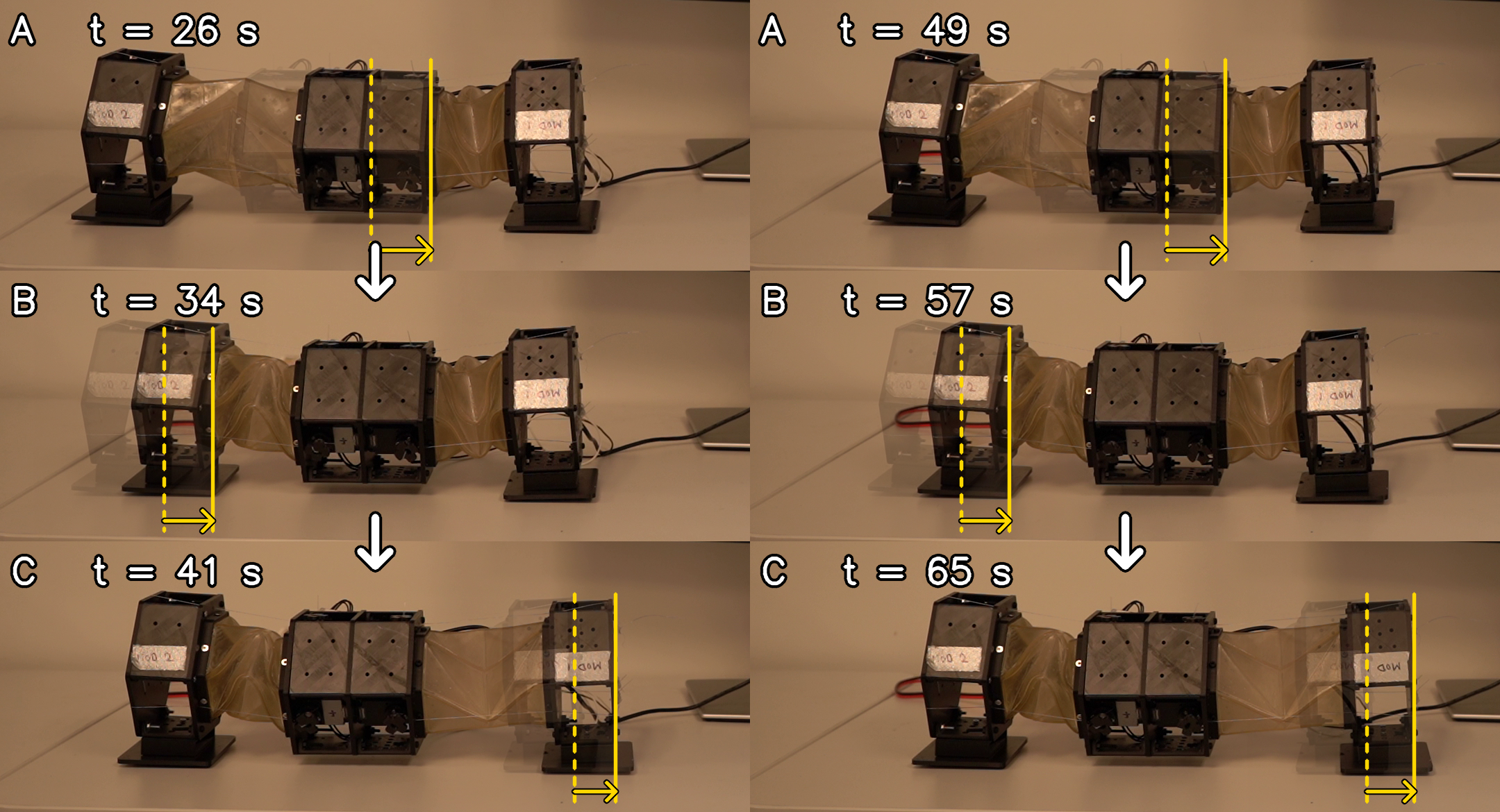}
    \caption{Demonstration of the load-shifting gait for the tendon-actuated Kresling robot with the three stages.}
    \label{fig:gait-hw}
\end{figure}
\label{sec:experimentalplan}
In this section, we elaborate on the experimental plan to validate the proposed Kresling model and controller on granular terrain.

\subsection{Kresling Model Validation}
\label{sec:model-validation}

The Kresling prototype implemented in the locomotor will be tested using an Instron universal testing machine to validate the modeling efforts. This setup will allow the collection of displacement-controlled load data, which will be used to inform the linear and hinge spring stiffness values of the model to best matched the physical Kresling module.

The Instron measures accurate axial force-displacement curves, but not bending, tilt, or twist. To explore this, a three-tendon rig, routed as on the robot and tracked by motion capture, will be used to measure the tilt under unequal tensions. Because the routing friction hides the absolute force, the two rigs must agree within defined error bars under equal tension, which will also bound the friction and mitigate its effect on the data collected. 

\subsection{Controller Validation}
\label{sec:controller-validation}

\begin{figure}
    \centering
    \includegraphics[width=0.75\linewidth]{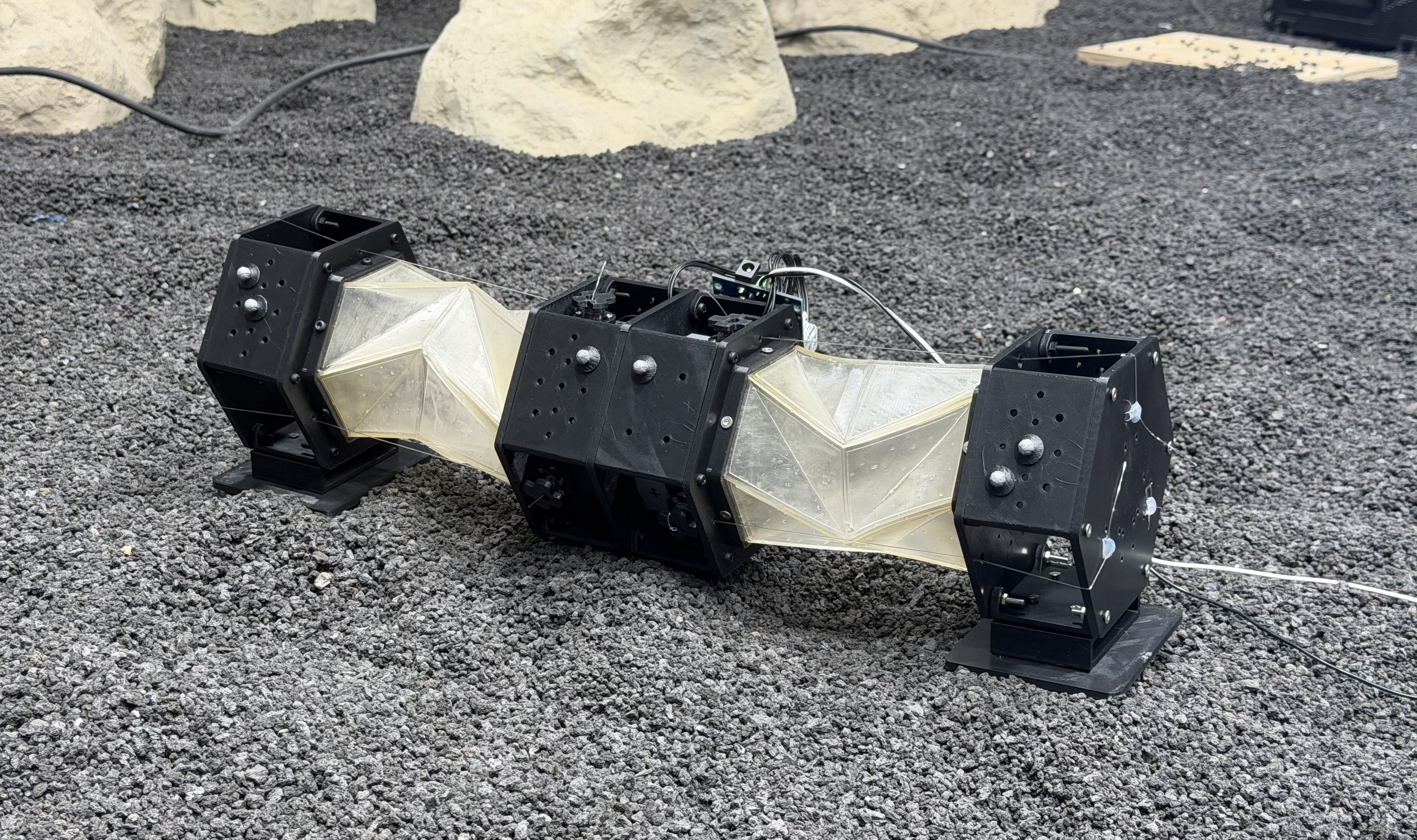}
    \caption{Locomotor pictured on granular terrain testing facility consisting of basalt granules. }
    \label{fig:granular_terrain}
\end{figure}

On a rigid floor, the open-loop gait advances the robot (Fig.~\ref{fig:gait-hw}). We next test the slip-aware controller on a granular track as shown in Fig. \ref{fig:granular_terrain}, with motion capture on the hub and pads as ground truth. We check that the on-board estimates of progress, slip, and $\hat r$ match motion capture, that slip begins where the rod model predicts, and that the controller outperforms the open-loop gait and a black-box optimizer in speed, slip, and cost of transport.

\section{Conclusion}
\label{sec:conclusion}

We presented a Kresling origami locomotor that has been designed specifically for navigating granular terrain. Through this study, we have made three contributions: (i) the extension of the truss-based analytical Kresling model through the addition of crease-folding stiffness; (ii) a locomotor design using two linear Kresling modules that can perform a three-stage crawling gait; (iii) a slip-aware control law that reacts to on-board sensing. To validate the work, we have laid out an experimental testing plan for the Kresling analytical model and the locomotor control law. The analytical model will be compared against physical 
load testing and the control system will be tested on granular terrain
. Overall, the results of this work show that the codesign of soft robotics hardware and adaptive controls can provide a solution for locomotion in granular terrain where surface friction is unpredictable.

\newpage
\bibliographystyle{unsrtnat}
\bibliography{references}

\end{document}